\documentclass[conference]{IEEEtran}
\IEEEoverridecommandlockouts

\usepackage{cite}
\usepackage{amsmath,amssymb}
\usepackage{graphicx}
\usepackage{booktabs}
\usepackage{array}
\usepackage{xcolor}
\usepackage{listings}
\usepackage{tikz}
\usetikzlibrary{arrows.meta,positioning,fit,backgrounds,calc,shapes.geometric,decorations.pathreplacing}
\usepackage[hyphens]{url}

\begin{document}

\title{Autoformalization as Knowledge Engineering:\\{\LARGE Towards Agents That Formalize Their World Models}}

\author{\IEEEauthorblockN{Kostas Stathis}
\IEEEauthorblockA{\textit{Department of Computing, Security and Mathematics}\\
\textit{Royal Holloway, University of London}\\
Egham, Surrey, United Kingdom\\
kostas.stathis@rhul.ac.uk}}

\maketitle

\begin{abstract}
Formalizing knowledge expressed in natural language is a key challenge of knowledge representation, and its bottleneck helped define knowledge engineering. Large language models reopen it as autoformalization: translating informal language into formal representations that machines can reason with. Mathematics came first, thanks to its checkers and libraries, but most domains lack both. We argue that autoformalization should be viewed not merely as a task of semantic parsing but as one of knowledge engineering, in which formal theories are constructed by making explicit the assumptions left implicit in the source text. Case studies in which LLM agents formalize strategic interactions, verify reasoning, and call symbolic solvers as tools show that syntax is increasingly reliable in constrained settings, while faithfulness---whether a formalization captures the intended meaning---remains the main open problem. We conclude with two proposals: NOVA, an agent that revises its formal world model when observations surprise it, and COMMONS, a methodology in which humans and agents jointly build and govern the formal theory libraries such agents depend on.
\end{abstract}

\begin{IEEEkeywords}
autoformalization, knowledge engineering, knowledge representation, large language models, neurosymbolic AI, logic programming, multi-agent systems
\end{IEEEkeywords}

\section{Introduction}

Knowledge that intelligent systems must act upon is mostly written in natural language, whereas reliable and explainable reasoning requires formal representations. Moving from one to the other has always been slow, expensive and dependent on scarce experts: the knowledge acquisition bottleneck that shaped knowledge engineering~\cite{feigenbaum77}.

Large language models (LLMs) offer an opportunity to change the economics of this problem. Their ability to translate between languages, including natural and formal languages, opens up the possibility of automating a process that has traditionally relied on costly human expertise. \emph{Autoformalization}, the automatic translation of informal language into formal representations~\cite{wu22,mensfelt26aaai}, provides a means of realizing this opportunity by combining the linguistic capabilities of LLMs with the rigorous reasoning capabilities of symbolic systems.

This paper, based on the author's keynote at KSE~2026, develops four claims. Formalization has two traditions in AI, and mathematics was the first to make it checkable at scale (Section~\ref{sec:background}). Autoformalization extends sentence-level translation towards theory construction, including assumptions the text leaves unsaid (Section~\ref{sec:semparse}). In constrained autoformalization tasks, syntax is increasingly reliable while faithfulness remains difficult (Section~\ref{sec:cases}). And with autoformalization as the interface, loosely coupled architectures make the link between neural and symbolic components inspectable, subject to semantic compatibility (Section~\ref{sec:lessons}). Section~\ref{sec:agenda} outlines a research agenda with two proposals: NOVA, an agent that formalizes its own world model online, and COMMONS, a methodology in which humans and agents act together as knowledge engineers.

Breaking the knowledge acquisition bottleneck requires additional effort that Section~\ref{sec:agenda} is attempting to identify: (a)~\emph{scale} -- formalizing faster than experts can by hand; (b)~\emph{faithfulness} -- checking that each formalization means what was meant; (c)~\emph{maintenance} -- revising theories as the world changes, with a record of why; (d)~\emph{governance} -- deciding who may change what and protecting rules that must not change; and (e)~\emph{tacit knowledge} -- formalizing what can be articulated while learning what people can only demonstrate.

\section{Background}\label{sec:background}

\subsection{Two traditions of formalization}

Autoformalization is usually told as beginning in mathematics, but in AI it has two traditions, sharing a root in early automated theorem proving: the Logic Theorist proved theorems of \emph{Principia Mathematica}~\cite{newell56,whitehead10}, and resolution made proof search uniform~\cite{robinson65}. Mathematics formalized texts so that proofs could be machine-checked, from Automath~\cite{debruijn68} and Mizar~\cite{matuszewski05} to proof assistants such as Isabelle~\cite{paulson94} and Lean~\cite{demoura21}. Logic and knowledge representation formalized knowledge about the world: McCarthy's advice taker~\cite{mccarthy59}, logic programming~\cite{kowalski74}, knowledge engineering and its bottleneck~\cite{feigenbaum77}, commonsense formalization~\cite{hayes79,lenat85}, the British Nationality Act as a logic program~\cite{sergot86}, and Attempto, which made translation automatic by restricting the input language~\cite{fuchs96}. Neural approaches came later~\cite{wang18,wu22}. No single tradition owns the problem of turning informal language into formal representations, but mathematics had the easier case in that a proof can \emph{be checked against axioms and libraries}, whereas a theory of action or social practice must also \emph{be tested against what its symbols denote in the world}.

\subsection{A definition}

A survey of 81 papers translating natural language into formal languages found parallel communities with few shared methods~\cite{mensfelt26aaai}. The survey proposes a common definition:

\begin{quote}\small
``Formalization from informal language $L_i$ to formal reasoning language $L_f$ with respect to a semantic equivalence criterion $E$ is the transformation of an expression in a domain-specific subset of $L_i$ into a well-formed and valid expression in $L_f$ that is semantically equivalent according to $E$. Autoformalization is formalization performed automatically by a computing system.''~\cite{mensfelt26aaai}
\end{quote}

The target $L_f$ has formal semantics and a reasoning apparatus (Lean, first-order logic, Prolog, answer set programming (ASP), PDDL, OWL). The criterion $E$ is task-relative: it fixes which aspects of the input's meaning must be preserved for the task at hand, not every aspect of meaning. Equivalence is with the \emph{intended} meaning in context, which includes what a competent reader takes for granted, not with the literal words; this is why a faithful formalization may have to add content the text leaves unstated (Section~\ref{sec:semparse}). Because $E$ is informal, practical systems use a computable criterion $V$ that approximates it, for example, by executing the formal representation and comparing its output with an expected result. The gap between what $E$ requires and what $V$ can establish is \emph{the faithfulness gap}, which runs throughout this paper. In terms of software engineering, well-formedness is \emph{verification} (building it right) and $E$ is \emph{validation} (building the right one)~\cite{boehm84}.

\subsection{Why mathematics went first}

In about two years, AI in mathematics has moved from solving problems to formalizing proofs to discovering results. Examples range from AlphaProof, whose formalizer turned about a million natural-language problems into Lean statements for training~\cite{hubert25}, through Gauss's formalization of the strong Prime Number Theorem~\cite{mathinc25}, to autonomous Lean proofs of open Erd\H{o}s problems~\cite{sothanaphan26,tsoukalas26}.

The proof kernel is the final arbiter: in one systematic study of AI-generated solutions to Erd\H{o}s problems, only 13 of 200 assessed candidate solutions (6.5\%) were meaningfully correct, and most of the technically correct ones were vacuous because they misread the intended problem~\cite{deepmind26}. Yet a kernel certifies only the proof, not that the statement means what was intended, so verification in mathematics is easier, not solved. What the kernel spares people is checking the reasoning, and the statement is usually short. The Riemann hypothesis, for instance, is a single line in Lean's Mathlib library~\cite{loeffler25}:
\begin{center}\scriptsize\texttt{$\forall$ s : $\mathbb{C}$, riemannZeta s = 0 $\to$ ($\neg\exists$ n : $\mathbb{N}$, s = -2*(n+1)) $\to$ s $\neq$ 1 $\to$ s.re = 1/2}\end{center}
A claimed Lean proof of this statement, announced in November 2026 and running to millions of lines, shows what remains~\cite{sciam26}. Humans are still needed in three places. The statement and the library definitions it relies on must be checked, and formal conventions can quietly differ from informal ones: in Lean, division by zero returns zero, so a formal statement may hold for reasons a mathematician would not accept, as with the vacuous solutions above. Informal mathematics also leaves conventions and ``obvious'' steps unsaid, which a formalizer must make explicit, as in any domain. And a machine-generated proof may be correct yet illegible: mathematics values understanding as well as certainty~\cite{thurston94}. Outside mathematics, even reasoning lacks a kernel, so the whole formalization must be checked. Most knowledge domains also lack a checker and a library, so building them is a knowledge engineering problem.

\section{From semantic parsing to formal theories}\label{sec:semparse}

Semantic parsing maps natural language to formal meaning representations~\cite{zelle96,zettlemoyer05,berant13,liang16,yu18}, and the common view, which our own framework shares~\cite{mensfelt26aaai}, treats it and autoformalization as one task. For knowledge engineering, however, a useful distinction concerns the \emph{scope of the output} (Table~\ref{tab:semparse}). A typical semantic parser maps an utterance to a logical form over a predefined schema, often evaluated by its denotation. \emph{Theory-level} autoformalization instead constructs interdependent definitions, rules and axioms, sometimes designing part of the vocabulary. Neither scope is exclusive to one research tradition: semantic parsers can resolve implicit content, and mathematical autoformalizers often translate isolated statements into fixed libraries.

\begin{table}[t]
\caption{Semantic parsing versus theory-level autoformalization: typical cases, in practice a spectrum}\label{tab:semparse}
\centering\footnotesize
\begin{tabular}{@{}>{\raggedright\arraybackslash}p{1.75cm}>{\raggedright\arraybackslash}p{2.75cm}>{\raggedright\arraybackslash}p{3.15cm}@{}}
\toprule
 & \textbf{Semantic parsing} & \textbf{Theory-level autoformalization} \\
\midrule
\textbf{Scope} & an utterance & a theory of interdependent rules \\
\cmidrule{1-3}
\textbf{Vocabulary} & fixed in advance (schema) & often chosen or designed \\
\cmidrule{1-3}
\textbf{Formal form} & instrumental & the product, reasoned with \\
\cmidrule{1-3}
\textbf{Evaluation} & denotation, execution accuracy & faithfulness and downstream reasoning \\
\cmidrule{1-3}
\textbf{Unstated content} & often constrained by schema & assumptions must be tracked \\
\bottomrule
\end{tabular}
\end{table}

\begin{figure}[t]
\centering
\begin{tikzpicture}[font=\scriptsize, x=0.95cm, y=1cm]
  \draw[-{Stealth[length=2.5mm]}, thick] (0,0) -- (8.6,0);
  \foreach \x/\t/\e in {0.9/{Fixed schema}/{classical semantic\\parsing, text-to-SQL},
                        4.2/{Fixed meta-language,\\domain symbols chosen}/{GDL-based case\\studies (GAMA, LELMA)},
                        7.5/{Open vocabulary}/{ontology generation,\\agents' world models}} {
    \fill (\x,0) circle (2pt);
    \node[above=3pt, align=center, font=\scriptsize\bfseries] at (\x,0) {\t};
    \node[below=3pt, align=center] at (\x,0) {\e};
  }
  \node[anchor=east, font=\scriptsize\itshape] at (8.6,-1.05) {more of the vocabulary designed by the formalizer};
\end{tikzpicture}
\caption{Vocabulary as a spectrum. The less the target vocabulary is fixed in advance, the more autoformalization becomes theory construction rather than translation.}\label{fig:spectrum}
\end{figure}
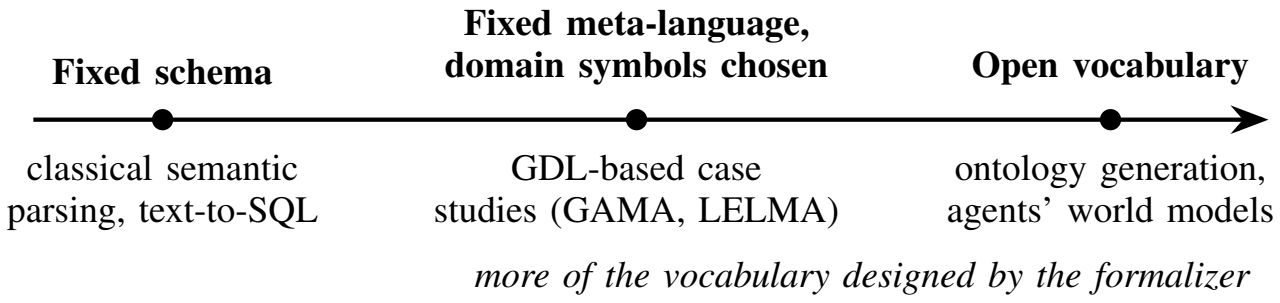

The last row matters most. Theory construction must distinguish what the text states, what follows from stated knowledge, and what the formalizer \emph{assumes} to complete an underspecified model. An assumption may be useful without being entailed by the text; recording its provenance and status is therefore part of knowledge engineering. A recent position paper makes a related case for theory-level autoformalization in mathematics~\cite{min26}. Translating what is said is only the start; the challenge is making implicit commitments explicit without silently treating hypotheses as facts. The case studies below use an extended Game Description Language, whose fixed meta-vocabulary acts like a schema, so they sit between the poles. At the other extreme (Fig.~\ref{fig:spectrum}), ontology generation and agents that write their own world models must design their vocabulary from scratch. The case studies therefore show the faithfulness gap at the constrained end of the spectrum; because the gap comes from unstated content, and unstated content grows as the vocabulary opens up, it can only widen towards theory construction.

A second way to draw the distinction is by purpose. Semantic parsing typically translates in order to \emph{execute}: the logical form is a program run to compute an answer, judged by its denotation~\cite{liang16}. Autoformalization translates in order to \emph{specify}: the formal representation states what holds, and is judged by faithfulness. The two meet in executable specifications, as in logic programming~\cite{kowalski79}, whose status software engineering has long debated~\cite{hayes89,fuchs92}: logic programs and game descriptions both specify and run. Execution then provides a computable check $V$, but not $E$: the prisoners' program of Section~\ref{sec:cases} runs, yet specifies the wrong game.

\section{Case studies}\label{sec:cases}

\subsection{Formalizing strategic interaction}

Our own work on autoformalization began with a practical goal: building agents that can take part in game-theoretic experiments in the laboratory, where a game is presented to participants as a scenario in natural language. Games also provide a ground truth against which formalizations can be \emph{evaluated}; in real use there is none, which is exactly why faithfulness matters. Our target language is a light version of GDL embedded in a logic program~\cite{mensfelt24}.

In a first step~\cite{mensfelt24}, we evaluated GPT-4o, with one-shot prompting and solver feedback on syntax, on 110 descriptions of five $2\times2$ games: standard and non-standard scenarios, with and without numerical payoffs. 98\% of the programs were syntactically correct on the first attempt; semantics, which we reviewed manually on 95 of the descriptions, was 88\% correct overall, and lower for non-standard descriptions.

We then turned the formalizer into an agent architecture, GAMA~\cite{mensfelt25gama}, with three levels of validation: syntactic (solver), runtime (agents playing tournaments) and semantic (exact match against target payoffs or, without numbers, game-specific constraints). Table~\ref{tab:gama} summarises our results with 2024--25 models on an improved version of the dataset.

\begin{table}[t]
\caption{GAMA correctness on 110 descriptions of five $2\times2$ games~\cite{mensfelt25gama}}\label{tab:gama}
\centering\footnotesize
\setlength{\tabcolsep}{4pt}\begin{tabular}{@{}lcccc@{}}
\toprule
& & & \multicolumn{2}{c}{Semantic, by payoffs} \\
\cmidrule(l){4-5}
Model & Syntactic & Semantic & stated & inferred \\
\midrule
Claude 3.5 Sonnet & 100\% & 76.5\% & 86\% & 67\% \\
GPT-4o & 99.82\% & 77\% & 86\% & 68\% \\
\bottomrule
\end{tabular}
\end{table}

With solver feedback, syntax was nearly perfect \emph{in this setting}; semantic performance remained lower, especially when the model had to infer payoffs not stated in the text. Our GAMA logs contain a telling example. Given the canonical Prisoner's Dilemma, with prison sentences of one, five and ten years, four of five Claude~3.5 Sonnet agents produced:

\begin{lstlisting}
% Payoff matrix (years in prison)
payoff('CONFESS', 'CONFESS', 5, 5).
payoff('SILENT', 'CONFESS', 10, 0).
payoff('CONFESS', 'SILENT', 0, 10).
payoff('SILENT', 'SILENT', 1, 1).
\end{lstlisting}

The program parses and plays its tournaments, and even comments that the numbers are years in prison; but the sentences are encoded as gains, so ten years becomes the best outcome and the game is no longer a Prisoner's Dilemma. The validation criterion $V$ (the program runs) is satisfied; the equivalence criterion $E$ (it means the story) is not. What went wrong is what was left unsaid: the text never states that prison is bad. Reading sentences as disutilities is a background assumption the formalizer must make explicit and test.

\subsection{Autoformalization as a verifier}

Our agents also had to reason about the games they played, and LLM reasoning contains subtle logical and arithmetic errors. With LELMA~\cite{mensfelt25lelma}, we reversed the direction of autoformalization, formalizing the \emph{reasoning} rather than the world. An LLM-Reasoner produces natural-language reasoning, an LLM-Translator turns its claims into queries from a set of templates, a Prolog solver evaluates them against the game, and failed queries are returned as natural-language feedback.

A trace from our logs illustrates the loop. In an obfuscated Prisoner's Dilemma (B for cooperate, R for defect; payoffs 1, 5, 0 and 3 for R/R, R/B, B/R and B/B), GPT-4o chose B as ``the more rational and safer strategy''. The translator produced the queries \texttt{higher\_guaranteed\_payoff('B','R')} and \texttt{highest\_guaranteed\_payoff\_choice('B')}; the solver evaluated both as false, since the worst case of B is 0 and that of R is 1; and the feedback ``choice B gives you lower guaranteed (worst-case) payoff than choice R'' led the reasoner to recompute the worst cases and choose R. The stated justification was false, and the solver caught it.

Across three games, we found initial reasoning free of payoff-related logical errors in only 22\% (GPT-4o) and 19\% (Gemini~1.0 Pro) of samples; LELMA detected errors with 84\% and 86\% accuracy, and after feedback correctness rose to 78\% and 37\%~\cite{mensfelt25lelma}. In the Prisoner's Dilemma, GPT-4o's cooperation rate fell from 97\% to 23\%. The caveats taught us as much as the results. The verifier is itself an autoformalizer: its translator produced both false positives and false negatives, so translation accuracy bounds detection. And we observed that feedback sometimes improved the reasoning simply by prompting the model to reconsider, even when the stated diagnosis was itself wrong.

\subsection{From pipeline to primitive}

To make the translate-run-inspect-repair loop reusable beyond our own pipelines, we built PrologMCP~\cite{mensfelt26mcp}, which exposes Prolog as a stateful tool through the Model Context Protocol. On a subset of PARARULE-Plus where the intended semantics of negation diverges from standard negation-as-failure, our formalizer agents remained near-perfect (1.00 with Claude Sonnet~4.6; 0.99 with GPT-4.1), while reasoning models dropped to 0.95 and 0.94, defaulting to the familiar reading of negation even when instructed otherwise. Our earlier work on negation in GPT models points to the same weakness~\cite{nguyen23xnot}. The formalizer shifts the burden from inference to translation; it does not remove the need for faithful translation.

\subsection{Further applications}

In law, meaning depends on definitions and context. With colleagues in AI and Law, we have combined deep learning and LLMs with the PROLEG system, legal knowledge bases and logic programming~\cite{nguyen23prolog,nguyen23lawgiba}, shown that LLMs alone fall short on legal abduction~\cite{nguyen23abd}, and modelled how a judge interprets definitions in context~\cite{mai25}. A faithful formalization must fix which reading of a term applies, and in which context, before any solver can help. In strategic reasoning, our LLM-enhanced reasoners build formal hypergames of nested beliefs to approximate human behaviour~\cite{trencsenyi26}, bringing us back to the laboratory experiments that motivated this work.

\begin{figure*}[t]
\centering
\begin{tikzpicture}[x=1.25cm,y=-1.05cm,font=\footnotesize,
  bx/.style={draw,thick,rounded corners=2pt,fill=white,align=center,minimum width=2.05cm,minimum height=0.7cm,inner sep=2pt}]
  \fill[gray!20] (1.05,2.35) rectangle (5.27,3.45);
  \fill[gray!20] (1.05,3.45) rectangle (7.57,5.2);
  \fill[gray!8] (5.27,2.35) rectangle (9.75,3.45);
  \fill[gray!8] (7.57,3.45) rectangle (9.75,5.2);
  \fill[gray!8] (1.05,5.2) rectangle (9.75,6.45);
  \draw[thick,gray,rounded corners=4pt] (0.85,2.12) rectangle (9.95,6.6);
  \node[anchor=north east,font=\scriptsize\bfseries,gray] at (9.9,2.14) {AGENT};
  \draw[dashed,rounded corners=2pt] (1.12,3.62) rectangle (5.13,5.13);
  \node[bx] (g) at (2.05,2.85) {Goals};
  \node[bx] (p) at (4.15,2.85) {Planner};
  \node[bx] (i) at (6.45,2.85) {Informalizer\\[-1pt]\scriptsize LLM: logic$\to$action};
  \node[bx,minimum height=0.9cm] (a) at (8.67,2.9) {};
  \node[font=\footnotesize] at (8.67,2.72) {Actuators};
  \fill[gray!40] ($(a.south west)+(0.06,-0.05)$) rectangle ($(a.south east)+(-0.06,-0.28)$);
  \node[font=\scriptsize] at (8.67,3.14) {norm guard};
  \draw[thick,rounded corners=2pt,fill=white] (1.23,3.72) rectangle (2.87,5.05);
  \node[font=\footnotesize] at (2.05,3.87) {Theory};
  \draw (1.23,4.02) -- (2.87,4.02);
  \node[font=\scriptsize] at (2.05,4.14) {self};
  \draw[gray!60] (1.23,4.26) -- (2.87,4.26);
  \node[font=\scriptsize] at (2.05,4.38) {physical};
  \draw[gray!60] (1.23,4.5) -- (2.87,4.5);
  \node[font=\scriptsize] at (2.05,4.62) {social};
  \fill[gray!40] (1.29,4.74) rectangle (2.81,4.98);
  \node[font=\scriptsize] at (2.05,4.86) {protected norms};
  \coordinate (tN) at (2.05,3.72); \coordinate (tS) at (2.5,5.05);
  \node[bx,minimum height=1.3cm] (h) at (4.15,4.38) {History\\[-1pt]\scriptsize external and\\[-2pt]\scriptsize internal events};
  \node[bx] (d) at (6.45,4.38) {Diagnosis};
  \node[bx] (k) at (8.67,4.38) {Know-how\\[-1pt]\scriptsize learned, tacit};
  \node[bx] (f) at (2.75,5.85) {Formalizer\\[-1pt]\scriptsize LLM: language$\to$logic};
  \node[bx] (s) at (5.7,5.85) {Surprise detector};
  \node[bx] (n) at (8.67,5.85) {Sensors};
  \node[bx,minimum height=3.9cm,minimum width=2.4cm] (e) at (11.45,4.36) {Environment};
  \draw[-{Stealth}] (tN)--node[right,pos=0.7,font=\scriptsize]{goal decision}(g.south);
  \draw[-{Stealth}] (g)--(p); \draw[-{Stealth}] (h)--(p); \draw[-{Stealth}] (p)--(i); \draw[-{Stealth}] (i)--(a);
  \draw[-{Stealth}] (a.east)--node[above]{act}(a.east-|e.west);
  \draw[-{Stealth}] (n.east-|e.west)--node[above]{sense}(n.east);
  \draw[-{Stealth}] (n)--(s);
  \draw[-{Stealth},dashed] (s)--node[above,font=\scriptsize]{surprise}(f);
  \draw[-{Stealth}] ($(f.north)+(0.5,0)$)--node[left,font=\scriptsize]{record}($(h.south west)+(0.12,0)$);
  \draw[-{Stealth}] (h)--(d);
  \draw[-{Stealth},dashed] (d.south west)--node[right,pos=0.25,font=\scriptsize]{what to revise}(f.north east);
  \draw[-{Stealth}] ($(f.north)+(-0.35,0)$)--node[left,pos=0.45,font=\scriptsize]{revise}(2.2,5.05);
  \draw[-{Stealth}] (n)--node[right,font=\scriptsize]{routine}(k);
  \draw[-{Stealth}] (k)--node[right,font=\scriptsize]{skilled action}(a);
  \draw[-{Stealth}] (k.south west)--node[below right,pos=0.35,font=\scriptsize,inner sep=1pt]{expectations}(s.north east);
  \draw[-{Stealth}] (i.south east)--node[left,pos=0.3,font=\scriptsize]{compile}(k.north west);
\end{tikzpicture}
\caption{NOVA: online autoformalization. System~1 (neural, light grey) holds the interface and know-how; System~2 (symbolic, darker grey) holds goals, the planner and the world model. Protected norms cannot be revised by the agent; only surprising observations are formalized and used to revise the theory.}\label{fig:online}
\end{figure*}
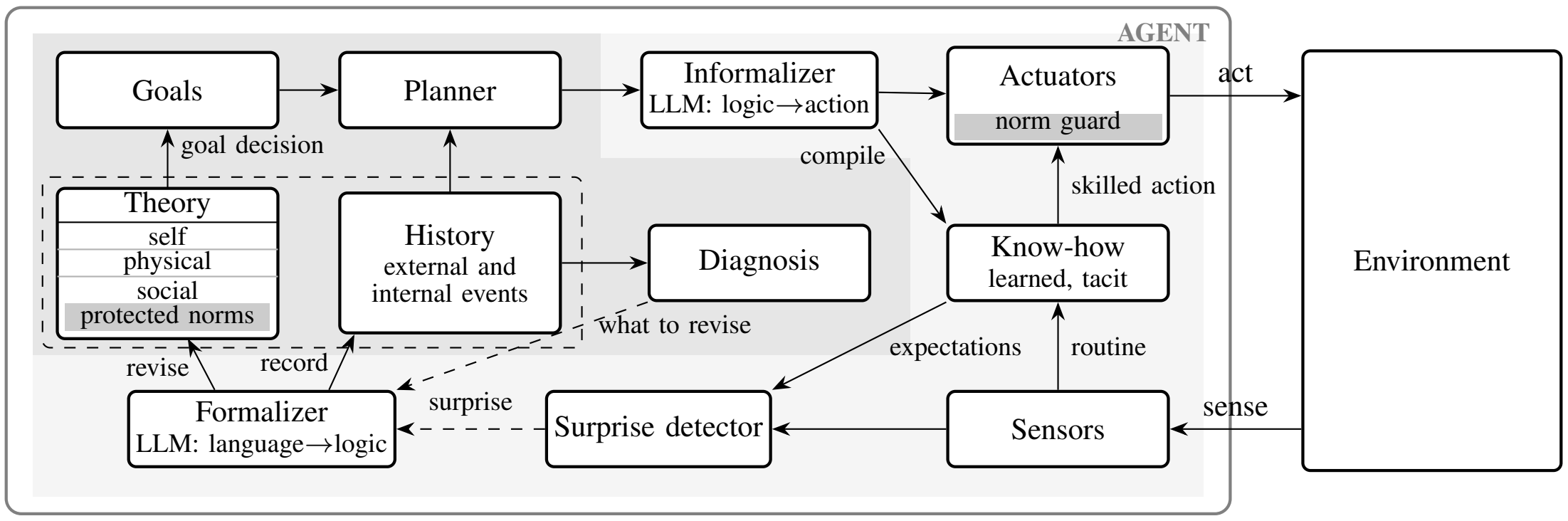

\section{Lessons for knowledge engineering}\label{sec:lessons}

\subsection{Autoformalization as a neurosymbolic mechanism}

In Kautz's taxonomy~\cite{kautz22}, autoformalization is of the form \textsc{Neuro}\,$|$\,\textsc{Symbolic}; GAMA adds a feedback loop, LELMA approaches \textsc{Neuro}[\textsc{Symbolic}], and AlphaProof \textsc{Neuro}:\textsc{Symbolic}$\to$\textsc{Neuro}. It is thus an interface mechanism several architectures rely on. What is new is this: in classical neurosymbolic AI, humans fix the symbolic vocabulary and the neural component grounds inputs into it; in autoformalization, \emph{the neural component writes the symbolic theory itself}, and the knowledge engineering step moves from designer to model.

\subsection{Loosely coupled, compositional, by design}

LLM-plus-solver pipelines are often criticised as only loosely coupled, with no shared representation or gradient. We take the opposite view: loose coupling is a feature. An explicit formal representation is an inspectable interface: the symbolic side can be checked against its own semantics, and components can be tested or replaced independently. Replacement is not automatically semantics-preserving, however: Prolog, ASP and SMT differ in their handling of negation and assumptions, so interfaces need stated semantics and conformance tests. Loose coupling supports modularity; compositional guarantees require additional arguments. The loose/tight distinction was already drawn for PROLEG~\cite{nguyen23prolog}.

There is also a deeper reason, rooted in the nature of knowledge itself, for keeping the components separate. Some knowledge can be said, such as regulations and procedures; some can only be shown, such as skills and expert judgement, the tacit knowledge of which ``we can know more than we can tell''~\cite{polanyi66}. A useful division of labour is to \emph{formalize what can be said} and then \emph{learn what can only be shown.} The two kinds overlap, so in practice we formalize what must be inspected and reasoned over explicitly, and learn what is better acquired through experience.

Two objections deserve a direct answer. \emph{Is a human not still needed?} Yes, in mathematics too (Section~\ref{sec:background}), although there the kernel spares people the reasoning; but autoformalization moves the human from author to reviewer, and reviewing a proposed rule may be cheaper than authoring it, although the saving depends on ambiguity and domain expertise. \emph{Why a formal theory rather than text or code, when both are generated by an LLM?} Because a formal theory can be checked (consistency, entailment, tests), revised rule by rule with a record of why, and it explains its conclusions; text can only be read. Code is itself a formal representation, at the soft end of the spectrum discussed next. Brittleness and computational cost are real, which is why the agent proposed in Section~\ref{sec:agenda} reasons formally only when surprised.

\subsection{Strong and soft autoformalization}

Systems can be placed on a spectrum by what is guaranteed after translation: a kernel-checked proof (proof assistants), a verdict within a fixed semantics (SMT, ASP or Prolog), or observed behaviour (executable models). The definition in Section~\ref{sec:background} restricts targets to languages for logical inference and automated reasoning; we propose extending it to any target whose execution can serve as $V$, provided the program is a model of the meaning of the input rather than merely a tool. The spectrum also has a qualitative break: with a proof assistant, humans check mainly the statement and its definitions, and the kernel checks the reasoning; with solvers and executable models, humans must check the whole formalization. The faithfulness gap is present everywhere on this spectrum: no kernel checks that the formal text means what the informal text meant. Closing this gap is the challenge not only for autoformalization, but for LLMs in general, if they are to be trusted.

\section{A research agenda}\label{sec:agenda}

\subsection{NOVA: online autoformalization}

Our first proposal is NOVA (\emph{Novelty-driven Online Validating Autoformalizer}), a descendant of the KGP model of agency~\cite{kakas08}. Fig.~\ref{fig:online} sketches an agent that performs knowledge engineering on its own world model. NOVA extends the perception--cognition--action loop of foundation agents~\cite{liu25} with an explicit \emph{abstraction} step between learning and reasoning: when an observation surprises the learned model, autoformalization abstracts it into the explicit theory over which the agent reasons. The cycle becomes perceive, learn, abstract, reason, act; the world model becomes hybrid, implicit in know-how and explicit in the theory; and COMMONS plays the role of the social level. Surprise drives abstraction refinement much as counterexamples do in counterexample-guided abstraction refinement~\cite{clarke00}: each revision refines the abstraction only where the world has shown it to be too coarse. An LLM acts as a two-way translator at the agent's boundary: a Formalizer turns observations into logic, and an Informalizer turns the planner's symbolic output into executable actions. The faithfulness gap therefore appears twice, on the way in and on the way out. The world model separates a theory (rules and effects) from a history (what happened), as in the Event Calculus~\cite{kowalski86} and KGP~\cite{kakas08}; revisions must account for past evidence, including uncertain or conflicting observations.

Four design choices make the world model more precise. First, as in KGP, \emph{goals} are generated by a goal decision capability reasoning over the theory, the history and the agent's preferences~\cite{kakas08}. Goals assigned by users or other agents arrive as language, so they are themselves autoformalized and recorded before being adopted, or not. Second, the \emph{history} records external events (observations, actions) and internal ones (goals, revisions, diagnoses), so diagnosis can tell a surprise caused by the world from one caused by the agent's own revision. Third, the \emph{theory} is divided into self, physical and social parts, because each is revised under a different authority. The physical theory (effects and dynamics) is revised by evidence; the self theory (capabilities, preferences, goal decision rules) by introspection; and the social theory partly by evidence, through models of other agents such as the hypergames of Section~\ref{sec:cases}, and partly not at all: its protected norms are set from outside the agent, as discussed next.

Fourth, \emph{know-how}, the agent's tacit knowledge, sits between sensors and actuators. It is learned rather than formalized, refined by routine observations, and grows as successful plans are compiled into habits, much as Soar compiles the results of impasse-driven deliberation into rules~\cite{laird87}. It gives the agent a fast route to action and supplies the expectations against which surprise is measured, so System~2 is engaged when the fast loop breaks down. Formalization and compilation thus perform Nonaka's externalization and internalization~\cite{nonaka95}.

Surprises trigger diagnosis, and periodic checks catch slow drift below the surprise threshold. Between surprises, the explicit theory checks observations through the predicted effects of plan steps, and can monitor a small set of safety-relevant predicates continuously; routine observations, which only update know-how, can be periodically abstracted into summary events in the history, so that revisions are checked against routine evidence as well as surprises. As with LLM-built PDDL and code world models~\cite{guan23,tang24}, online interaction tests observational adequacy; but equally predictive theories can differ in meaning, so environmental feedback cannot by itself certify faithfulness.

NOVA's System~1 is not a single LLM. LLMs serve only as translators at the boundary; perception uses vision models; know-how combines learned skills with a predictive model, initially as simple as outcome counts; and a small surprise detector computes the surprisal $-\log_2 P(o \mid \text{expectations})$ (in bits) of each observation $o$, flagging those above a threshold or contradicting a plan step's predicted effect. System~2 is symbolic: theory modules, a read-only module for protected norms, an append-only history, and reasoners for goal decision, planning and abductive diagnosis, in which the LLM may propose explanations and a solver rejects inconsistent ones. Choosing among surviving explanations also requires preferences for minimal change, evidential support, or further tests; consistency alone does not identify the correct revision.

\emph{A worked example.} Consider an office delivery robot. Its theory states that door B can be passed and that Room~214 is reached via corridor B; a protected norm forbids using the fire exit except in emergencies. A request to take a parcel to Room~214 is formalized as a goal, and the planner chooses corridor B. At 10:00, door B opens as expected; know-how, having seen it open in 49 of 50 daytime passes, assigned this outcome a probability of about 0.98, so its surprisal is about 0.03 bits, far below a threshold of, say, 3 bits. Nothing is formalized. At 18:30, the same request meets a closed door: \emph{access denied}, revealing that know-how had not conditioned on the time of day. The surprisal is about 5.6 bits, and the plan's predicted effect is contradicted. The formalizer turns the denial, and a sign reading ``corridor B closed to robots after 18:00'', into facts; diagnosis proposes \texttt{can\_pass(door\_b, T) :- T < 18:00}, citing the sign and recording the assumption that the restriction applies generally. Because the revision makes the robot more cautious, it can be adopted locally, but it remains a defeasible hypothesis until its scope and authority are checked. The planner's fastest alternative uses the protected fire exit, which the norm guard blocks; the second plan, via the lift, succeeds.

\subsection{COMMONS: a knowledge engineering super-agent}

The protected norms are the part of the social theory that the agent cannot revise itself: safety rules, legal obligations, ethical constraints and organisational policies. Their authority does not come from evidence, so a surprise cannot falsify them; an agent that finds a norm unworkable may only propose a revision upwards. They constrain goal decision and planning, the formalizer cannot write to them, and only compliant plans are compiled into habits; a norm guard on the actuators checks outgoing actions against constraints it can evaluate, in the spirit of shielding in safe reinforcement learning~\cite{alshiekh18}. Separating obligations from desires has a long history in agent architectures~\cite{broersen01}; what is new is that norms are themselves formalized from language, placing the faithfulness gap at the most critical layer: a wrongly formalized regulation would be followed faithfully and could not be revised by the agent.

\begin{figure}[t]
\centering
\begin{tikzpicture}[font=\scriptsize, x=0.92cm, y=-1cm]
  \foreach \i/\r/\d/\c in {0/Governors/{set goals; sign off faithfulness}/{Human reviewer, domain owners},
                           1/Regulators/{revise library policies}/{Regulator},
                           2/Arbitrators/{judge conflicts, violations}/{Critic, Tester},
                           3/Managers/{implement policies; handle failures}/{Curator},
                           4/Workers/{monitor sources; execute changes}/{Elicitor, Formalizer}} {
    \fill[gray!12, rounded corners=2pt] (0,{\i*0.56}) rectangle (8.2,{\i*0.56+0.5});
    \node[anchor=west, font=\scriptsize\bfseries] at (0.12,{\i*0.56+0.14}) {\r};
    \node[anchor=west, font=\tiny, text=gray!60!black] at (0.12,{\i*0.56+0.36}) {\d};
    \node[anchor=west, draw, rounded corners=3pt, fill=white, inner sep=2pt] at (4.3,{\i*0.56+0.25}) {\c};
  }
  \draw[thick, decorate, decoration={brace, amplitude=4pt}] (-0.1,2.74) -- (-0.1,0) node[midway, left=5pt, rotate=90, anchor=south, font=\scriptsize\bfseries] {SUPER-AGENT};
  \node[cylinder, shape border rotate=90, aspect=0.2, draw, thick, fill=white, minimum width=3.6cm, minimum height=0.8cm, font=\scriptsize\bfseries] (lib) at (4.1,4.05) {Formal theory library};
  \draw[{Stealth[length=2.2mm,width=2mm]}-{Stealth[length=2.2mm,width=2mm]}, very thick] (4.1,2.8) -- (lib.north) node[midway, right=4pt, font=\scriptsize] {monitor / execute};
  \node[anchor=west, font=\tiny\itshape, text=gray] at (6.05,4.05) {governed element};
\end{tikzpicture}
\caption{COMMONS: knowledge engineering roles in the layers of a self-governed super-agent~\cite{stathis10}, governing a library of formal theories.}\label{fig:superagent}
\end{figure}
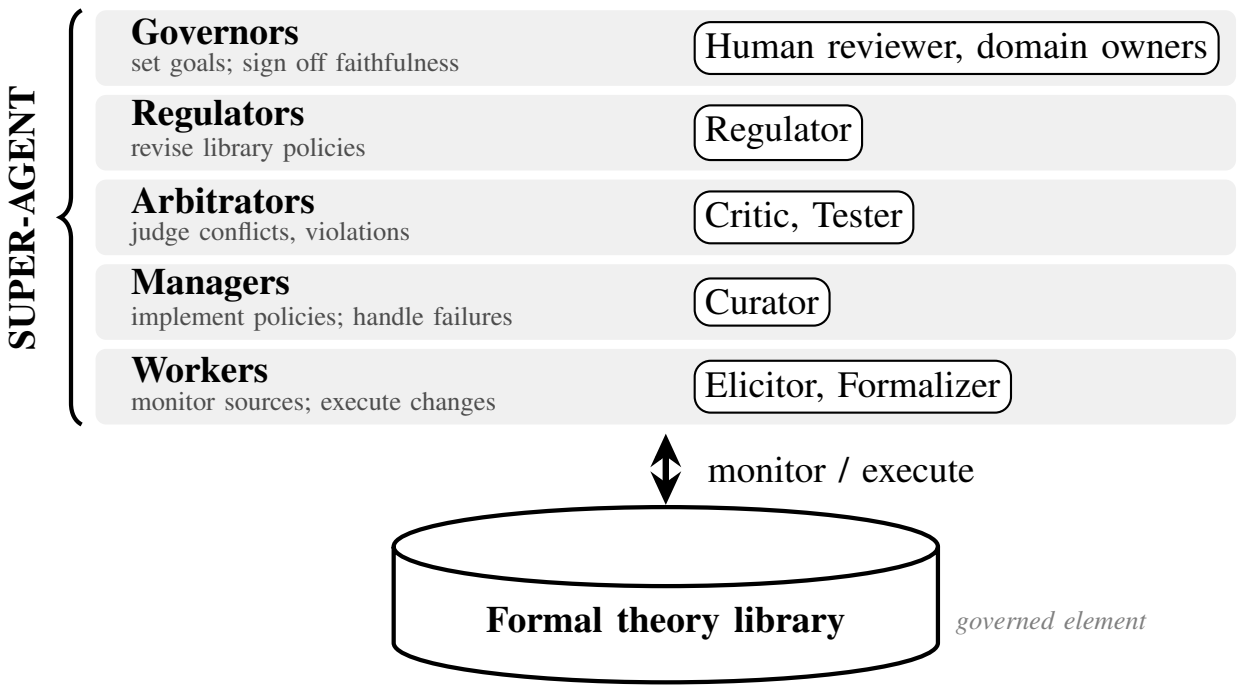

Who decides what such an agent may not rewrite? Our second proposal is COMMONS (\emph{Collective Oversight and Management of Machine-formalized Ontologies, Norms and Specifications}), a methodology that organises humans and agents who engineer knowledge as a \emph{super-agent}: a virtual organisation governing a complex resource and, from the outside, behaves as a single self-governed agent~\cite{stathis10}. Here the governed resource is a library of formal theories (Fig.~\ref{fig:superagent}), which we treat as a knowledge commons: a shared resource governed by institutions rather than by a single owner, in the sense of Ostrom~\cite{ostrom90} and of the knowledge commons~\cite{hess07}. Its layers mirror her design principles: clear rules and boundaries (protected norms and a shared vocabulary), collective choice (Regulators and Governors), monitoring (Workers and Managers), conflict resolution (Arbitrators) and nested organisation (the layers themselves). COMMONS is also related to Constitutional AI~\cite{bai22} and its variant~\cite{huang24}, which govern AI behaviour via explicit, human-authored principles. A constitution, however, is written in natural language used during training, whereas COMMONS keeps its protected norms formal and enforces them at run time; learned dispositions and explicit checks protect against different failures.

 Outwardly, the super-agent seeds online agents with domain theories, vocabularies, tests and protected constraints, and judges the revisions they propose. Revising the rules that govern behaviour, the \emph{regulate} capability, was the hardest to model when the architecture was proposed~\cite{stathis10}; autoformalization can now support it, but does not settle authority or faithfulness.

Roles are occupied by humans, agents or both: the higher the layer, the more human. Governors are always human, and protected norms are changed only by humans; Regulators draft policy changes for human approval; Critics, Testers, the Curator, Elicitors and Formalizers can be agents, with humans resolving disputes, handling escalations and reviewing where required. As trust grows, more changes can become routine, but a Governor's role never passes to an agent.

The library holds, for each domain, theories, a shared vocabulary, acceptance tests, the Regulator's policies (including which changes are routine), the provenance of every rule, and a version history. Agents read from it and propose to it, but never write to it directly; it can be a version-controlled repository with an automated pipeline playing the Critic and the Tester.

\emph{The example continued.} At design time, the Elicitor gathers floor plans, access policies and fire regulations; the Formalizer writes the theory; the Critic and Tester check it; the Regulator protects the fire-exit rule; the Governors sign off; and every robot is seeded from version~1. After its 18:30 surprise, the robot proposes its revision with the evidence from its history. The Critic finds no contradiction and the Tester replays past deliveries; neither check establishes the sign's full meaning, so the Curator accepts it as version~2 only if the sign's authority and scope meet the Regulator's policy. Every robot then receives it without meeting the same surprise. A proposal that touched a protected norm, such as using the fire exit when the lift is broken, would instead be escalated to the Governors. The rules themselves change only for specific reasons: agents' disagreements, a new regulation, patterns of similar proposals, or norms that keep blocking useful actions.

\subsection{Self-improvement and co-improvement}

In machine learning, self-improvement usually means models that improve their own parameters, data and rewards, acting as their own judges~\cite{yuan24}; co-improvement instead has humans and AI improve together~\cite{weston25}. NOVA and COMMONS combine the two at different layers. The agent improves its own knowledge autonomously, but that knowledge is explicit, checked outside the model and recorded; the protected norms and judgements of faithfulness are improved jointly by humans and agents in COMMONS. Knowledge-based self-improvement thus improves what we can read, and leaves the rules to co-improvement.

\subsection{Open challenges}

Testable directions include \emph{benchmarks} that measure syntax, inferred assumptions and behaviour separately, \emph{faithfulness audits} against expert interpretations, and \emph{versioned theory libraries} with regression tests~\cite{min26}. Key experiments are whether surprise-triggered revision reduces cost without missing gradual drift, and whether independent review in COMMONS improves rule quality.

\emph{Safety.} A self-revising agent is also an attack surface: a forged sign could induce a harmful revision. NOVA's protected norms, norm guard and escalation follow the runtime-assurance pattern, in which an unverified component operates within a verified safety envelope~\cite{sha01}; we add \emph{asymmetric revision}: an agent may make itself more cautious autonomously, but becoming less cautious requires higher authority. Certificates for neural components~\cite{katz17} and guaranteed-safe AI~\cite{dalrymple24} establish formal properties relative to a world model and a specification; autoformalization is how those are built, so their faithfulness remains the open question. A natural synthesis is \emph{proof-carrying revisions}~\cite{necula97}: each proposed revision comes with a machine-checkable certificate that protected norms still hold and acceptance tests pass.

\emph{Who checks the checker?} Verification by autoformalization risks a regress: in LELMA, the checking queries are themselves produced by an LLM~\cite{mensfelt25lelma}. The regress cannot be eliminated, only stopped at a point one chooses to trust: a kernel or solver on formal input; the environment, whose induced world models must reproduce observed transitions~\cite{tang24}; a translation thin enough to audit, such as fixed query templates; or accountable humans, such as COMMONS's Governors. The regress stops where checking is cheaper than generating, or where someone is accountable for the check. These choices make the trust boundary explicit, not infallible.

\section{Conclusion}

Autoformalization revives one of the oldest problems of knowledge representation with a new tool. Our case studies show reliable syntax in constrained tasks but persistent difficulty in preserving intended meaning. If machines can be taught to formalize, they may also become knowledge engineers themselves; NOVA and COMMONS are a proposal for getting there responsibly.

Classical results bound this agenda. Like the identification of effective computability with a formal model of computation, faithfulness relates an informal notion to a formal one, so it can be supported by evidence but not proved. No general procedure can decide whether programs satisfy a non-trivial semantic property~\cite{rice53}; a consistent system of sufficient strength cannot prove its own consistency, which suggests that the regress of checking cannot be closed from inside a system~\cite{godel31}; theories cannot in general be identified from positive observations alone~\cite{gold67}; and combining agents' judgments requires a choice of procedure, not just logic~\cite{arrow51,list02}. Conversely, decidable fragments, rational belief revision~\cite{agm85} and learning from negative evidence show where guarantees are possible.

These limits apply to LLMs as to any computational system, and autoformalization brings them to the surface: they are not overcome simply by more data or compute. Learning mostly from positive examples, LLMs cannot be expected to converge to the intended theory of a domain from text alone, and alignment to aggregated preferences inherits social-choice limits~\cite{conitzer24}. The results are worst-case, but they show that guarantees must come from restrictions, external checks or accountable people, the division of labour argued for here. Probabilistic logics~\cite{deraedt07,richardson06} shift rather than remove the limits: they can keep weighted alternative readings and make learning from positive data possible in a probabilistic sense~\cite{horning69}, but inference becomes harder, LLM-produced probabilities need checking like rules, and protected norms should remain hard constraints.

Beyond the challenges of Section~\ref{sec:agenda}, two avenues for further research follow: possibility results for NOVA and COMMONS under stated assumptions, and probabilistic world theories combined with hard normative constraints. NOVA and COMMONS need to be part of a new research direction, \emph{toward general autoformalization}, connecting the communities this paper has drawn on~\cite{tga27}.

\section*{Acknowledgment}
The author has benefited from discussions with Agnieszka Mensfelt, Vince Trencsenyi, Angeliki Koutsoukou-Argyraki, David Tena-Cucala and Santiago Franco. The author also thanks Nguyen Le Minh for the invitation to give a keynote at KSE~2026. This work was supported by a Leverhulme Trust International Professorship Grant (LIP-2022-001).

\emph{Disclosure:} this paper was edited with the assistance of Claude (Anthropic), but it describes the author's own intent and experience.

\end{document}